\documentclass[
  aps,
  prx,
  reprint,
  superscriptaddress,
  amsmath,
  amssymb,
  floatfix
]{revtex4-2}
\usepackage{graphicx}
\usepackage{bm}
\usepackage{dcolumn}          
\usepackage{braket}
\usepackage{comment}
\usepackage[caption=false]{subfig}
\usepackage{multirow}
\usepackage{silence}
\usepackage{hyperref}         
\hypersetup{colorlinks=true,allcolors=blue}

\begin{document}

\title{From Explainability to Information Control: \\ Feature Unlearning with Tensor Networks
}

\author{Maximilian R. Scharf}
\email[Contact author: ]{maximilian.scharf@tensor-solutions.com}
\affiliation{Tensor AI Solutions GmbH, 89284 Pfaffenhofen an der Roth, Germany}
\affiliation{Institute for Complex Quantum Systems, Ulm University, 89081 Ulm, Germany}
\affiliation{Dipartimento di Fisica e Astronomia G. Galilei, Università degli Studi di Padova, I-35131 Padova, Italy}

\author{Marco Trenti}
\affiliation{Tensor AI Solutions GmbH, 89284 Pfaffenhofen an der Roth, Germany}
\affiliation{Institute for Complex Quantum Systems, Ulm University, 89081 Ulm, Germany}

\author{Timo Felser}
\affiliation{Tensor AI Solutions GmbH, 89284 Pfaffenhofen an der Roth, Germany}

\date{\today}

\begin{abstract}
Trustworthy machine learning requires mechanisms to explain and selectively correct learned dependencies. We introduce an information-theoretic approach to feature unlearning in tensor networks (TNs) that exploits model-intrinsic entanglement entropy to control feature dependence after training. Using entropy regularization and Schmidt truncation, we establish conditions for structural feature invariance in Born-normalized TN classifiers. Experiments on credit-risk and income classification benchmarks show that feature unlearning can approach the predictive performance of retraining from scratch at substantially reduced computational cost. However, removing sensitive features does not necessarily reduce group disparities, as correlated variables may retain sensitive information. These findings distinguish structural feature removal from bias mitigation and certified unlearning. Our work positions information-theoretic explainability as a mechanism for targeted, auditable model intervention in high-risk AI applications under the EU AI Act and motivates future research on correlation-level unlearning.
\end{abstract}

\maketitle


\section{\label{sec:intro}Introduction}
Machine-learning models increasingly support decisions with direct consequences for individuals, including access to credit, employment, healthcare, and essential services. Beyond predictive accuracy, trustworthy AI requires mechanisms to examine, challenge, and, where necessary, correct learned decision mechanisms \citep{rudin2019stop,EUAIAct2024}. This raises a fundamental question: can we identify, understand and selectively control the information learned by a model while preserving its predictive performance?

Many approaches to explainable artificial intelligence (XAI) rely on post-hoc methods, including feature attribution, perturbation techniques, local surrogate models, and Shapley-values \citep{Ribeiro2016,Lundberg2017}. However, their fidelity, stability, computational cost, and relationship to the model's internal representation remain important challenges \citep{rudin2019stop,Yeh2019}. Translating explanations into targeted model interventions has been explored through explanation-based training constraints, such as input-gradient regularization in neural networks \citep{Ross2017}. This motivates architectures in which explainability measures are directly accessible properties of the learned representation.

Tensor networks (TNs) provide such a framework. Originally developed to efficiently represent quantum many-body systems, TNs express high-dimensional functions through structured networks of lower-dimensional tensors \citep{Schollwoeck2011, FelserMontangero2026,Felser2021PhD}. Their applications include supervised machine learning \citep{Stoudenmire2016,Novikov2017} and combinatorial optimization \citep{Cavinato2021}. Of particular relevance to XAI is the direct access to information-theoretic properties of the learned representation. Entanglement entropy and correlations extracted from TN models can reveal feature relevance, guide feature reduction \citep{Felser2021} and increase robustness \citep{Scharf2026SAR}. These findings suggest that the same quantities used to characterize a learned representation can also be exploited to actively modify it.

The selective removal of learned information is closely related to the emerging field of \emph{machine unlearning}, which seeks to eliminate the influence of selected training data without retraining from scratch \citep{Guo2020,koloskova2025}. Beyond individual training samples, recent work has investigated the removal of features and labels \citep{Warnecke2023,Xu2024} and the implications of unlearning for algorithmic fairness \citep{Oesterling2024}. While TN-based approaches are naturally able to identify degrees of freedom in the model that can be discarded with minimal loss of predictive performance, we investigate the complementary problem of suppressing a trained model's direct dependence on a predefined input feature, irrespective of its learned relevance. We introduce an information-theoretic framework for
\emph{feature unlearning} in TNs based on entropy regularization and Schmidt truncation. We evaluate predictive performance and computational cost against retraining from scratch on the German Credit \citep{german_credit} and Adult \citep{adult} datasets.

Credit scoring illustrates the regulatory relevance of
this approach. The EU Artificial Intelligence Act generally
classifies AI-based credit scoring of natural
persons as high-risk \citep{EUAIAct2024,EUAIActOmnibus2026}. In this context, the ability to identify and selectively suppress the influence of sensitive attributes provides valuable technical evidence for model auditing and regulatory compliance. However, removing a sensitive attribute does not necessarily eliminate its influence on predictions, as correlated features may retain sensitive information and act as proxies \citep{Datta2017,Kusner2017}. Thus, we further investigate whether feature unlearning reduces sensitive information recoverable from model outputs and disparities between demographic groups.

\section{\label{sec:tnml}Tensor Networks for Machine Learning}
\subsection{Tensor networks}
A tensor network (TN) is a set of tensors $\mathcal{T}=\{T^{(n)}\}_{n=1}^N$, where each tensor $T^{(n)}\in\mathbb{C}^{d_{n,1}\times\cdots\times d_{n,r_n}}$ in the network has order $r_n$ and an associated set of indices $I_n=\{i_{n,1},\ldots,i_{n,r_n}\}$ with $\dim i_{n,k}=d_{n,k}$. Each index is shared by at most two tensors. The set of \emph{links}
$\mathcal{V}:=\bigcup_{i\neq j}(I_i\cap I_j)$
contains all indices shared by two tensors, while indices
appearing only once are called \emph{open indices},
$I:=\left(\bigcup_{n=1}^N I_n\right)\setminus\mathcal{V}$,
with $r:=|I|$. 

The \emph{contraction} of a complete TN $\mathcal{T}$ yields a single order-$r$ tensor
\begin{equation}
    T=\sum_{v_1}\cdots\sum_{v_m}T^{(1)}_{I_1}\cdots T^{(N)}_{I_N}
\end{equation}
by contracting all links $v_i\in\mathcal{V}$. The resulting tensor $T$ retains exactly the open indices $I$. Restricting the dimensions of the links enables low-rank representations of high-order tensors with potentially substantial reductions in the number of parameters.

Note that in practice it is often not feasible to perform the actual contraction of a TN, due to the exponential dependence of the number of parameters of $T$ on the order $r$. However, other operations such as the overlap between two TNs can be computed efficiently in many cases even though they require the contraction of both TN.

\begin{figure}
    \centering
    \includegraphics[width=0.95\linewidth]{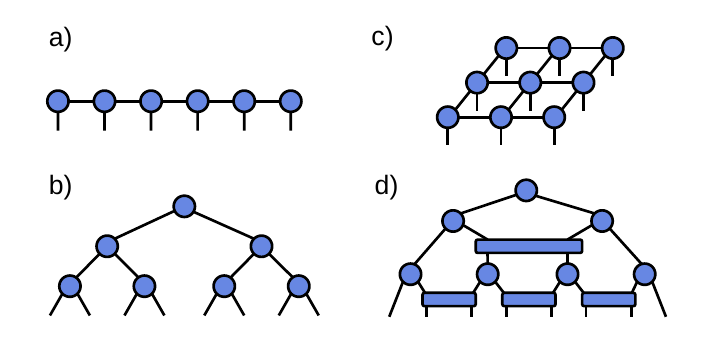}
    \caption{Examples of popular TN geometries. The shapes in blue represent the tensors, the lines correspond to indices. When a line connects two tensors, the index is virtual and is implicitly contracted. The examples include a) Matrix Product States (MPS), b) Tree Tensor Networks, c) Projected Entangled Pair States (PEPS) and d) the Multi-Scale Renormalization Ansatz (MERA).}
    \label{fig:architectures}
\end{figure}

The links of a TN can also be interpreted as the edges of an undirected graph, where the tensors are the nodes. This allows for a graphical representation of a TN as a graph. Typically, the nodes (tensors) are depicted as closed shapes like a circle, and the open indices of the tensors are added as additional edges that are only connected to one node. In Fig.~\ref{fig:architectures}, one can see the graphical representation of common TN architectures.

In this work, we will focus on \emph{loopless} TN \cite{Silvi2019} whose graph does not contain any closed loops (Fig.~\ref{fig:architectures} a and b). The advantage of this type of TN is that they can be \emph{isometrized} or \emph{gauged}, such that all but one tensor of the network are isometric (see e.g. \cite[Sec.~4.4]{Schollwoeck2011}, \cite[Sec.~5.2]{FelserMontangero2026}). The non-isometric tensor is referred to as the isometry center. This drastically reduces the computational complexity of many operations such as the computation of the norm, which is simply given by the norm of the isometry center. It also enables the efficient computation of the entanglement entropy, which will be discussed in more detail in Sec.~\ref{sec:explainability}.

\subsection{Supervised learning}
In this Section, we summarize the application of TN to machine learning, in particular supervised learning.
For a more detailed introduction to the topic see e.g. \cite{Stoudenmire2016}, \cite[Chapter 13]{FelserMontangero2026}.

Supervised learning with TN is based on a linear decision function
\begin{equation}
    \ket{f(\boldsymbol{x})}=W\ket{\Phi(\boldsymbol{x})}
\end{equation}
with a $D$-dimensional feature vector $\ket{\Phi(\boldsymbol{x})}$ and a $L\times D$ weight matrix $W$, where $L$ is the output dimension or the number of classes for a classification task.

We define the confidence of the model for class $j$ via the Born-rule
\begin{equation}
    p_j=\frac{|f_j|^2}{||f||_2^2}=\frac{\sigma_{jj}}{\textrm{Tr}{\sigma}}
    \label{eq:conf}
\end{equation}
with a density matrix
\begin{equation}
    \sigma = \ket{f}\bra{f} = W\ket{\Phi}\bra{\Phi}W^{\dagger}\,.
\end{equation}
Note that $\sigma$ is not normalized in general, so one needs to divide by the trace to obtain a normalized probability vector. An important consequence of this normalization is that the predicted class probabilities are invariant under multiplication of the output vector by a nonzero scalar. This property provides the mathematical basis for the feature removal procedure introduced in Sec.~\ref{sec:unlearning}.

In order to realize non-linear decision boundaries with this setup, the data points $\boldsymbol{x}\in X= X_1\times\cdots\times X_n$ have to be embedded into a higher dimensional space with a feature map $\Phi:X\rightarrow\mathbb{C}^D$, with $D > \dim{X}$. The most common feature map for tensor network machine learning (TNML) is given as the Kronecker product
\begin{equation}
    \ket{\Phi(\boldsymbol{x})}=\ket{\phi_1(x_1)}\otimes\cdots\otimes\ket{\phi_n(x_n)}
    \label{eq:fmap}
\end{equation}
of \emph{local} feature maps $\phi_i:X_i\rightarrow \mathbb{C}^{d_i}$. In this work, we will encode numerical features as
\begin{equation}
    \ket{\phi(x)}=\begin{pmatrix}\cos(x\pi/2)\\\sin(x\pi/2)\end{pmatrix},\quad x\in[0,1]
    \label{eq:spin-map}
\end{equation}
and categorical features via one-hot encoding
\begin{equation}
    \ket{\phi(x)}=\ket{x}\,,\quad x\in\{1,...,C\}\,,
    \label{eq:one-hot}
\end{equation}
where $C$ is the number of categories and $\ket{x}$ are the computational basis states with $(\ket{x})_i=\delta_{xi}$. Note that the two local feature maps can be combined arbitrarily, allowing us to process mixed numerical- and categorical features directly.

\begin{figure}
    \centering
    \includegraphics[width=0.9\linewidth]{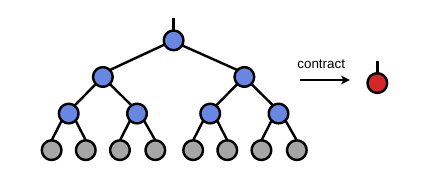}
    \caption{Graphical representation of a TTN model with eight features. The mapped feature vectors $\ket{\Phi(\boldsymbol{x})}$ in gray represent the input, and the TTN model, depicted in blue, has an additional open index at the top that corresponds to the label index. The output vector $f(\boldsymbol{x})$ in red is obtained by contracting the model with the input, starting from the bottom.}
    \label{fig:model}
\end{figure}

Similar to conventional kernel methods, constructing the full $D$-dimensional feature vector is not feasible in many cases. Instead of utilizing the kernel-trick to circumvent this problem, we will reshape the weight matrix to a $L\times d_1\times\cdots\times d_n$ tensor and represent it as a tensor network where only a small number (typically one or two) of the open indices appear in a single tensor. The local features can then be contracted one by one with the respective tensors of the TN, which allows an efficient computation of the decision function without explicitly working in the exponentially large space (see Fig.~\ref{fig:model} for a graphical representation). Beyond computational efficiency, the explicit association of each input feature with an individual open index provides a natural partition of the learned representation. This structural property enables feature-resolved
information-theoretic analysis and forms the basis for the targeted model interventions developed in this work.

The TN model is trained by minimizing a loss function
$\mathcal{L}(\mathcal{D}, \mathcal{T})$ that depends on the TN parameters $\mathcal{T}$ and a dataset $\mathcal{D}:=\{(\boldsymbol{x}_i, y_i)\}_{i=1}^N$ with samples $\boldsymbol{x}_i$ and corresponding labels $y_i\in\{1,...,L\}$. A common choice is the mean squared error (MSE) given by
\begin{equation}
    \mathcal{L}(\mathcal{D}, \mathcal{T}) = \frac{1}{N}\sum_{\boldsymbol{x},y\in\mathcal{D}}\sum_{l=1}^L||f_l(\boldsymbol{x},\mathcal{T}) -\delta_{l,y}||^2\,.
    \label{eq:mse}
\end{equation}

The main hyperparameter of a TN model that controls the expressivity and the number of parameters is the \emph{bond dimension} $\chi$, which is defined as the maximum dimension of the links.

\section{\label{sec:explainability}Global explainability}
In this work, we focus on \emph{global explainability}, which characterizes properties of the trained model across the input space, complementing local explanations of individual predictions. A distinctive property of suitable TN architectures is that information-theoretic quantities can be computed directly from the learned weight representation without requiring an additional reference dataset or sampling procedure \citep{Felser2021, Ran2023}. These quantities provide model-intrinsic diagnostics of how features are coupled to the remaining representation and to the output. We consider two complementary quantities, feature entropy and mutual information, and compare them with permutation importance as a model-agnostic measure of predictive dependence. Importantly, the differentiable structure of these information-theoretic quantities also enables their incorporation into the learning objective, connecting model analysis with targeted model intervention.

Originally, tensor networks have been developed to efficiently represent the state vector of many-body quantum systems. In this framework, the open indices correspond to particles and the virtual indices encode the entanglement between them. The key idea of quantum-inspired machine learning is to interpret a TNML model as a many-body quantum system where the features and the label correspond to particles. This is possible due to the choice of feature map (Eq.~\ref{eq:fmap}) that encodes each feature independently through a local feature map, allowing the interpretation of individual feature vectors and the output as the state vectors of quantum particles. We can then use tools from quantum information to analyze the distribution of entanglement between the features and the output, thereby gaining insights into how the model processes information and makes decisions.

\subsection{\label{sec:entropy}Entropy as measure for feature importance}

The von Neumann entanglement entropy of a density matrix $\rho$ is defined as
\begin{equation}    
    S(\rho)=-\operatorname{Tr}(\rho\ln\rho)=-\sum_i\lambda_i\ln\lambda_i\,
\end{equation}
where $\lambda_i$ denote the eigenvalues of $\rho$. For a bipartite pure state, the von Neumann entropy of either reduced density matrix quantifies the entanglement between the two subsystems.
We associate the trained weight tensor $W$ with the normalized pure state \begin{equation}
    \ket{w}:=\frac{\operatorname{vec}(W)}{\lVert W\rVert_F}\,,
\end{equation}
and the corresponding density matrix $\rho=\ket{w}\bra{w}$.

We define the \emph{feature entropy} $S_i=S(\rho_i)$ as the entanglement entropy between the subsystem associated with feature $X_i$ and the remaining model, including all other features and the output. Feature entropy quantifies the degree of non-separability of the corresponding feature index from the remaining weight representation. It therefore provides a model-intrinsic indicator of feature relevance that captures dependencies involving multiple features \citep{Felser2021}. Its interpretation is distinct from performance-based importance measures, since it characterizes the structure of the learned representation independently of a particular evaluation dataset or performance metric. Of particular importance for the present work is the limiting case $S_i=0$, for which the corresponding feature factorizes from the remaining weight tensor. As shown in Sec.~\ref{sec:unlearning}, this provides a sufficient condition for feature invariance of Born-normalized predictions wherever they are defined.

In loopless TN, the entanglement entropy can be computed efficiently without explicitly computing the partial trace. By isometrizing the network towards the site that contains the index corresponding to the feature in question and performing a singular value decomposition on said tensor, the squared singular values are equal to the eigenvalues of $\rho_i$. This is referred to as the Schmidt decomposition that allows for the whole model to be expressed as
 \begin{equation}
    \ket{w}=\sum_{i=1}^r\sigma_i\ket{u_i}\otimes\ket{v_i}\,.
\end{equation}
The singular values $\sigma_i$ are also called Schmidt values in this context. For more details, we refer to \cite[Sec.~4.1]{Schollwoeck2011} that derives this identity for MPS.

\subsection{\label{sec:mi}Mutual information}
Another important metric in quantum information theory is the mutual information (MI) between two subsystems $A$ and $B$, defined as
\begin{equation}
    I(A;B)= S(\rho_A) + S(\rho_B) - S(\rho_{AB})\,.
\end{equation}
Quantum mutual information quantifies the total correlations between two subsystems, including both classical and quantum contributions. Unlike entanglement entropy for a pure bipartition, it can be evaluated between arbitrary disjoint subsystems of the learned representation. We distinguish two quantities of particular relevance to explainability. The feature--output mutual information $I(X_i;Y)$ characterizes correlations between an input feature and the output index, while the feature--feature mutual information $I(X_i;X_j)$ provides insight into correlations encoded between input features. These quantities characterize the learned weight representation and need not coincide with statistical correlations in the underlying dataset. In particular, feature--feature mutual information can help identify candidate proxy relationships and motivate targeted interventions on learned correlations.

In contrast to classical mutual information, quantum mutual information satisfies
\begin{equation}
    I(A;B)\leq
    2\min\{S(\rho_A),S(\rho_B)\}\,,
\end{equation}
which must be taken into account when comparing model-intrinsic and data-derived correlations.

\subsection{\label{sec:permutation-importance}Permutation importance}
A standard measure for feature importance that is model agnostic, meaning it can be applied to virtually any ML framework, is the permutation importance. Unlike the TN specific metrics, the PI does require a reference dataset, and an evaluation metric like the loss function or the accuracy. 
The idea is to measure the average deviation in the evaluation metric when the values of the feature in the reference dataset are randomly permuted, compared to the non-permuted value. If the feature is important, breaking the relationship between the label and the feature will result in a larger deviation than for less important features. Like the MI between the feature and the output, this method ignores correlations between different features and might give misleading results for highly correlated features \cite{strobl2008conditional}. Furthermore, it is subject to a sampling error as the average deviation is approximated with a finite number of permutations. Especially for small reference datasets, this can lead to unreliable results.

\section{\label{sec:unlearning}Feature unlearning}
\begin{figure*}
    \centering
    \includegraphics[width=0.7\linewidth]{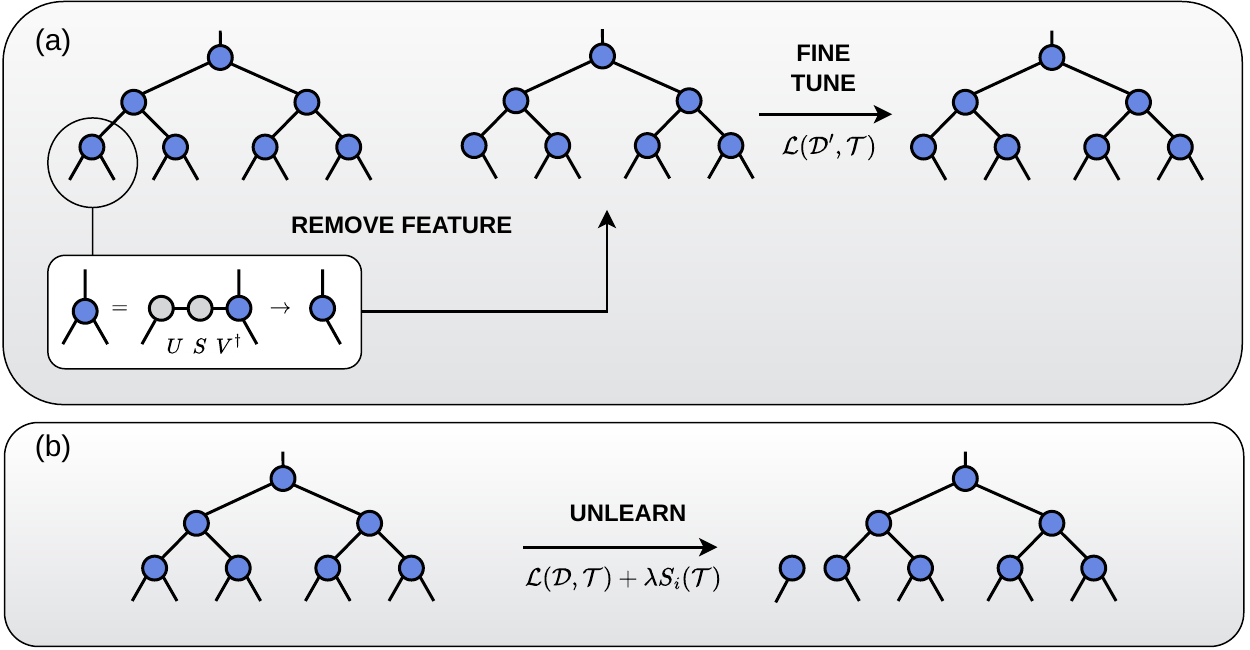}
    \caption{Sketch of the two methods two unlearn or remove a feature from a TTN model. In both examples, the first feature from the left is considered. (a) Direct feature removal through a rank-one truncation of the corresponding Schmidt-values. The truncated model can then be fine-tuned on the reduced dataset $\mathcal{D}'$ where the column corresponding to the removed feature was deleted. (b) In the unlearning method, the model is trained on the full dataset $\mathcal{D}$ with the feature entropy $S_i=S(\rho_i)$ added to the loss function as a regularization term. When the entropy goes to zero, the tensor that processes the feature factors and the feature is "disconnected" from the model. Since minimization of the regularized loss alone does not guarantee this, one can perform a final rank-one truncation to guarantee $S_i=0$.}
    \label{fig:methods}
\end{figure*}

The information-theoretic quantities introduced in Sec.~\ref{sec:explainability} provide a direct connection between the characterization and modification of learned representations. While feature selection aims to identify a subset of relevant input variables, feature unlearning addresses the complementary problem of suppressing the dependence of an already trained model on a predefined feature, irrespective of its predictive relevance. We exploit the entanglement structure of TNs to develop two complementary strategies: direct feature removal through Schmidt truncation and feature unlearning through entropy regularization. Both approaches rely on the relationship between feature separability and the invariance of normalized model predictions.

\paragraph*{Structural feature invariance}
Consider a TN classifier with a product feature map as defined in Eq.~\eqref{eq:fmap} and class probabilities obtained through Born normalization (Eq.~\eqref{eq:conf}). If the feature entropy $S(\rho_i)$ vanishes, the weight tensor factorizes across the bipartition associated with feature $i$,
\begin{equation}
    W=W'\otimes\bra{w_i}\,.
\end{equation}
The corresponding output vector is therefore
\begin{equation} 
    \ket{f(\boldsymbol{x})} = \underbrace{\langle w_i|\phi_i(x_i)\rangle}_{\alpha_i(x_i)}W'\ket{\Phi'}\,,
\end{equation}
where $\ket{\Phi'}$ denotes the product of the remaining local feature vectors. For $\alpha_i(x_i)\neq 0$ and $W'\ket{\Phi'}\neq 0$, the normalized class probabilities satisfy
\begin{equation}
    p_j(\boldsymbol{x}) = \frac{|\alpha_i|^2|f'_j|^2}{|\alpha_i|^2\lVert f'\rVert_2^2} = \frac{|f'_j|^2}{\lVert f'\rVert_2^2}\,,
\end{equation}
with $\ket{f'}=W'\ket{\Phi'}$. Hence, the normalized predictions are independent of $x_i$, and the corresponding input feature can be removed from the classifier.

\paragraph*{Direct feature removal}
Building upon this, a feature $X_i$ can be directly removed from a model by truncating all but the largest Schmidt values of the corresponding decomposition, thereby setting $S(\rho_i)=0$. This has the advantage that it can be performed without access to the original training data $\mathcal{D}$. One can expect this approach to perform well in those cases where the feature entropy $S(\rho_i)$ is low in the original model, and the truncated Schmidt values are close to zero. With access to the training data, the truncated model can be fine-tuned with a reduced dataset $\mathcal{D}'$ made up of the remaining features of the training set (see Fig.~\ref{fig:methods} (a)), to improve the predictive performance after removal. 

\paragraph*{Entropy-regularized feature unlearning}
Enabled by the differentiability of the feature entropy, one can include an entropy-regularization term in the optimization objective
\begin{equation}
    \mathcal{L}'(\mathcal{T},\mathcal{D})=\mathcal{L}(\mathcal{T},\mathcal{D})+\lambda S(\rho_i)
    \label{eq:unlearning}
\end{equation}
where $\mathcal{L}(\mathcal{T},\mathcal{D})$ is the original loss function, with the goal of reducing the relevance of feature $X_i$ (see Fig.~\ref{fig:methods} (b)). The regularization parameter $\lambda$ controls the trade-off between predictive performance and feature separability. While entropy regularization encourages the suppression of feature dependence, exact structural invariance requires vanishing feature entropy, which can be achieved by a final explicit rank-one truncation.
Unlike direct removal followed by fine-tuning, entropy regularization can exploit the original feature during the adaptation process.

\section{\label{sec:experiments}Numerical Experiments}

In the following, we investigate three complementary aspects of feature unlearning:
\begin{enumerate}
\item How effectively can a predefined feature be removed while preserving predictive performance and reducing computational cost compared with    retraining from scratch?
\item Does eliminating direct dependence on a sensitive attribute also reduce group disparities and the recoverability of sensitive information?    \item Do the outputs of the modified model reveal additional information about the removed feature compared with a model retrained without it?\end{enumerate}
We address the first question using the German Credit dataset \citep{german_credit} and investigate the remaining questions using the Adult dataset\citep{adult}.
For all experiments we used a TTN architecture and optimized it with the Riemannian trust region algorithm \cite{Willner2025}. Models are initialized using the unsupervised algorithm introduced in \cite{Stoudenmire2018}, making the complete training procedure deterministic.

\subsection{Feature removal and predictive performance}
As a first example, we will use the German credit-scoring dataset \cite{german_credit}, where the goal is to assess the credit risk of an applicant from a total of 20 mixed numerical and categorical features. The dataset contains 1000 samples, which we randomly split into 700 training and 300 test samples. For tuning of hyperparameters we remove another $20\%$ of the training set as validation set, which will be added to the training set again for the final training runs. Note that the dataset is unbalanced as $70\%$ of the samples have a good credit rating, which is addressed by a cost matrix
\begin{center}
\begin{tabular}{c|c c|}
     & good & bad \\
   \hline
   good & 0 & 1 \\
   bad  & 5 & 0\\
\end{tabular}
\end{center}
where rows correspond to the true and columns to the predicted score. This cost matrix is required for the dataset and penalizes false positives stronger. We realize this with a weighted MSE loss function.

\begin{figure*}
    \centering
    \includegraphics[width=\linewidth]{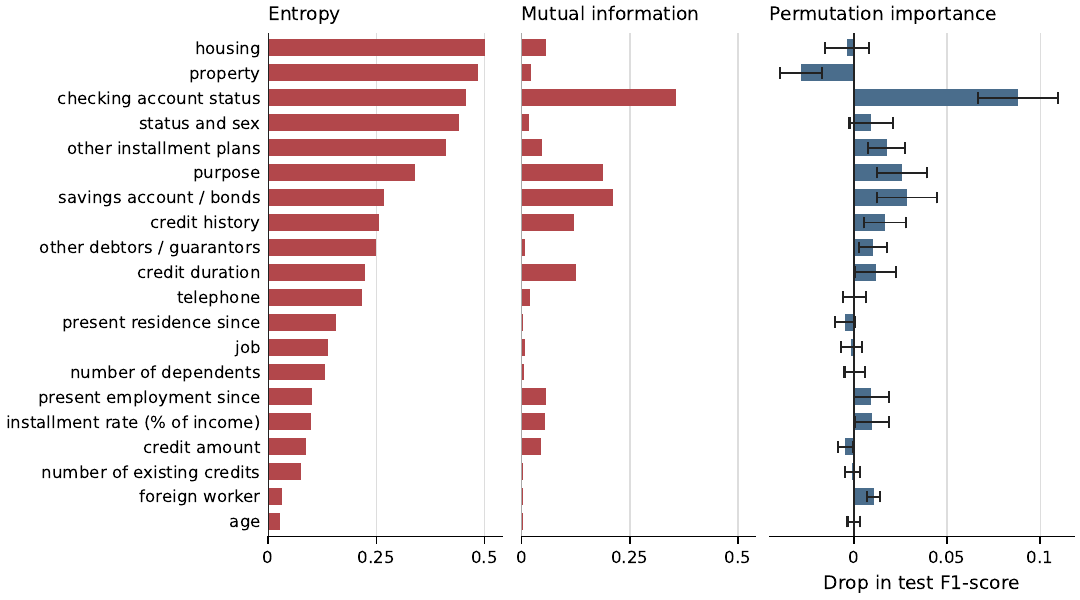}
    \caption{Feature importance metrics for the baseline model of the credit scoring dataset, sorted by the feature entropy. Intrinsic TN quantities are colored in red. The MI is measured between the specific feature and the output $I(X_i;Y)$ in the model itself, not the data. The PI is computed w.r.t. the F1 score using the test set and averaged over 100 permutations, the error bar indicates the standard deviation. A negative PI means that the model's performance \emph{increased} on average by shuffling the feature. Note, that the PI is not a reliable measure for feature importance here as it depends on a small, noisy test set. Nevertheless, the standard deviation of the PI correlates strongly with the feature entropy (Spearman correlation $r=0.87$) and also with the MI ($r=0.82$). This makes sense, as the standard deviation of the PI indicates how much the feature affects the output, while "positive" and "negative" changes to the F1-score can cancel out.
    }
    \label{fig:baseline-measures-credit}
\end{figure*}

In a preprocessing step, we convert the ordered categorical features ("job", "number of existing credits" and "present employment since") to numerical features, as the categories are inherently ordered. The numerical features are encoded using the feature map introduced in Eq.~\eqref{eq:spin-map} and the remaining categorical features are one-hot encoded (Eq.~\eqref{eq:one-hot}). Using a validation set, we found that a maximum bond dimension of two is sufficient to achieve good results, while larger values quickly lead to overfitting. The baseline model with all features achieves a test accuracy of $60\%$ and a precision of $90.2\%$. Note that the strong emphasis on precision is a result of the cost matrix, which favors precision over accuracy. In Fig.~\ref{fig:baseline-measures-credit}, one can see a comparison between the three feature importance measures introduced in Sec.~\ref{sec:explainability}.

For a credit scoring model, it might be necessary to remove sensitive and discriminating features after training, for example due to regulatory changes. In this dataset, the feature "status and sex", which categorizes applicants based on their marital status and sex, falls into this category. In the following, we will remove this feature using four different methods. The first method is to retrain the model without the feature, which acts as a reference comparison. The second method is to directly remove the feature by discarding all but one of the respective Schmidt values, thereby setting the entanglement entropy to zero. In the third method the model where the feature is removed is finetuned with the remaining features (Fig.~\ref{fig:methods} b)). Finally, we will also unlearn the feature by adding the feature entropy to the loss function (Fig.~\ref{fig:methods} a)). The model is then trained until the feature entropy is negligible, which is already the case after a few epochs. The hyperparameter of Eq.~\eqref{eq:unlearning} was set to $\lambda=2.0$ after tuning with the validation set. In Table \ref{tab:credit-unlearning} one can see a comparison of the final evaluation metrics for the different methods. The metric \emph{efficiency} is defined as $t_r/t_a$, where $t_a$ is the runtime of the unlearning algorithm and $t_r$ the runtime of retraining from scratch.
The best result is achieved by the fine-tuning method, which even slightly outperforms the retrained model, at a fraction of the runtime. Unlearning is even faster, and also achieves results comparable to the retrained model. Simply removing the feature from the model leads to a slight drop in performance, but since the feature was not particularly important to begin with (compare Fig.~\ref{fig:baseline-measures-credit}), the deviation is small. 

To validate that the feature really has been removed by the feature unlearning method, we can compute the PI of the final model. As expected it is exactly equal to zero with no variance, both after removing and unlearning. For the fine-tuned model, the feature was completely removed and is no longer part of the input.

\begin{table*}[]
    \centering
    \caption{Comparison of the different methods to remove the feature "status and sex" from the baseline model for the German credit scoring dataset.}
    \label{tab:credit-unlearning}
    \begin{ruledtabular}
    \begin{tabular}{c | c  c  c  c  c}
        Method & Accuracy & Precision & Recall & F1-score & Efficiency \\
        \hline
        Direct removal & 0.593 & 0.900 & 0.471 & 0.619 & 13650 \\
        Removal + fine-tuning & \textbf{0.613} & \textbf{0.920} & \textbf{0.491} & \textbf{0.640} & 4.9 \\ 
        Entropy regularization & 0.603 & 0.917 & 0.476 & 0.627 & 17.4 \\
        Retraining & 0.593 & 0.879 & 0.486 & 0.626 & - \\
        \hline
        Baseline & 0.600 & 0.902 & 0.481 & 0.627 & - \\
    \end{tabular}
    \end{ruledtabular}
\end{table*}

\begin{table*}[]
    \centering
    \caption{Comparison of the different methods to remove the most important feature "checking account status" from the baseline model for the German credit scoring dataset.}
    \label{tab:checking-account}
    \begin{ruledtabular}
    \begin{tabular}{c | c  c  c  c  c}
        Method & Accuracy & Precision & Recall & F1-score & Efficiency \\
        \hline
        Direct removal & 0.487 & \textbf{0.900} & 0.300 & 0.450 & 14167 \\
        Removal + fine-tuning & 0.557 & 0.897 & 0.414 & 0.567 & 1.6 \\ 
        Entropy regularization & 0.517 & 0.874 & 0.362 & 0.512 & 16.7 \\
        Retraining & \textbf{0.560} & 0.890 & \textbf{0.424} & \textbf{0.574} & - \\
        \hline
        Baseline & 0.600 & 0.902 & 0.481 & 0.627 & - \\
    \end{tabular}
    \end{ruledtabular}
\end{table*}

As a stress test, we can also unlearn the most relevant feature of the baseline model, which is "checking account status" according to both the output-feature MI and the PI. The results are shown in Table \ref{tab:checking-account}. This time, the retrained model achieved the best results, closely followed by the fine-tuned model. Unlearning the feature through entropy regularization does not work as well in this case, even though it is still better than simply removing the feature without additional training.

Taken together, these experiments demonstrate a feature-dependent trade-off between computational efficiency and predictive performance. For the less influential feature, entropy regularization achieves predictive performance comparable to retraining at substantially reduced computational cost. For the more influential feature, direct removal followed by fine-tuning recovers a larger fraction of the predictive performance. These observations motivate investigating whether model-intrinsic information measures can also guide the selection of an appropriate unlearning strategy.

\subsection{Bias analysis}\label{sec:bias-analysis}
An important question is whether the unlearning methods actually completely remove the information about the feature from the model, or rather teach it to infer the information from the remaining features. Furthermore, we examine the effect on \emph{fairness}, and whether unlearning a discriminating feature can make models fairer, i.e., less biased with respect to the corresponding demographic groups. To study this, we consider the Adult dataset \citep{adult}, where the task is to predict whether the annual income of an individual exceeds a certain threshold based on census data. Due to many sensitive features, it is a widely used dataset in the context of fairness and bias. Another peculiarity of the dataset is the fact that the feature "sex" can sometimes be inferred from the feature "relationship", which, among others, contains the categories "husband" and "wife". This makes it an ideal candidate for studying the effects of the unlearning algorithms on proxy-features. Furthermore, the dataset contains a total of 48842 samples that are already split into a training- and test set. With a larger number of samples compared to the previous dataset, statistical analyses such as accuracy or the PI become more reliable.
\begin{figure*}
    \centering
    \includegraphics[width=0.8\linewidth]{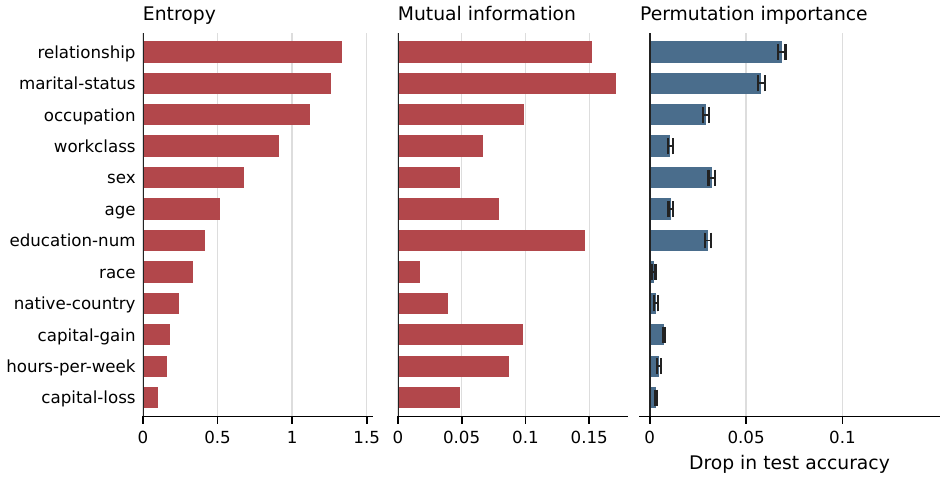}
    \caption{Feature importance metrics for the baseline model of the adult dataset, sorted by the feature entropy. The PI is averaged over 100 permutations, and computed with respect to the test accuracy. Since the adult dataset is much bigger than the German credit scoring dataset in terms of number of samples, the values are more reliable here. The standard deviation of the PI again correlates strongly with the feature entropy (Spearman correlation $r=0.90$) and to some extent with the MI ($r=0.66$). Now that they are more reliable, the actual values of the PI correlate stronger with the MI ($r=0.79$).
    }
    \label{fig:baseline-measures-adult}
\end{figure*}

\begin{figure*}
    \centering
    \includegraphics[width=.92\linewidth]{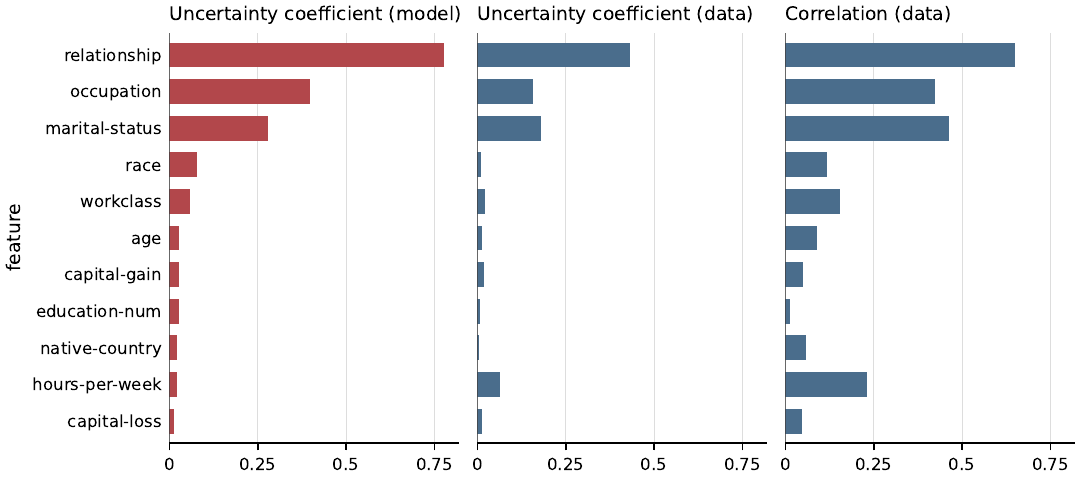}
    \caption{Comparison of the correlations with the feature "sex" in the trained baseline model (red) and in the training data (blue). The uncertainty coefficient of the feature "sex" with the respective feature is given by the MI between the two features, divided by the entropy of "sex". It can be computed for the model, based on the entanglement entropy, or for the training data based on the Shannon entropy. It quantifies how much can be revealed about the feature "sex" when knowing the other feature. The correlation in the data is measured by the absolute value of Pearson's r for numerical features and by Cramer's V (bias corrected) for categorical features. Since "sex" is a binary feature in the dataset, the two metrics are comparable.}
    \label{fig:correlations}
\end{figure*}

\begin{table*}[]
    \centering
    \caption{Comparison of performance-, fairness- and bias metrics for the adult dataset.}
    \label{tab:adult}
    \begin{ruledtabular}
    \begin{tabular}{c|c c c c c c}
        \multirow{2}{*}{Model} & \multirow{2}{*}{Accuracy} & \multirow{2}{*}{F1-score} & $|\Delta$Accuracy$|$ & $|\Delta$Accuracy$|$ & $|\Delta\textrm{DP}|$ & Probe AUC \\
        & & & sex flipped & male-female & male-female & sex \\
        \hline
        Removal + fine-tuning & \textbf{0.842} & \textbf{0.900} & \textbf{0.008} & 0.114 & \textbf{0.177} & 0.699 \\
        Entropy regularization & 0.840 & 0.899 & 0.009 & 0.113 & 0.184 & 0.706 \\
        Retraining & 0.839 & 0.898 & 0.013 & \textbf{0.109} & 0.180 & \textbf{0.697} \\
        \hline
        Baseline & 0.841 & 0.900 & 0.017 & 0.110 & 0.159 & 0.717 \\
        
    \end{tabular}
    \end{ruledtabular}
\end{table*}
Using the standard MSE loss function (Eq.~\eqref{eq:mse}), the baseline model with $\chi=6$ achieves a test accuracy of 84.1\%. The feature importance metrics are displayed in Fig.~\ref{fig:baseline-measures-adult}. Computing the \emph{uncertainty coefficient} between the feature "sex" and each of the remaining features in the model, which is based on the MI $I(X_i;X_j)$, reveals a strong correlation with the feature "relationship" that is also present in the training data (compare Fig.~\ref{fig:correlations}), suggesting that the model has learned the special relationship between the two variables. As mentioned before, a high MI between two features in the model is not conclusive evidence for a proxy-feature. In this case however, we know that this is the case, suggesting that the MI is in fact a good indicator.

In the following, the feature "sex" is removed from the model with the same methods as in the previous section. In Table \ref{tab:adult}, one can see that both unlearning via entropy regularization and removal plus fine-tuning achieve similar predictive performance as the original and the retrained model. Apart from the accuracy and the F1-score, the table also contains various fairness and bias metrics. The first is the change in accuracy when flipping the sex of the individuals. Notably, not only the actual "sex" feature was flipped here (this would have no impact on the models where this feature was unlearned/ removed), but also its proxy feature, i.e., the categories "husband" and "wife", to check whether the model is really invariant to gender or instead learned to infer the sex from the feature "relationship" when possible. Furthermore, we also compute two standard fairness metrics, the accuracy gap and the \emph{demographic parity} (DP) gap between the two groups "male" and "female". The demographic parity is defined as the rate of positive predictions within a certain group. Both should be close to zero in a fair model. Finally, we also compute the so so-called probe AUC, which measures how much information of a specific feature (in this case "sex") can be inferred from the model's output alone. The value ranges from 0.5 (no recoverable information) to 1.0 (fully recoverable). If the unlearning methods really remove the information of the feature from the model, the probe AUC should be significantly lower than in the original or the retrained model. Since the labels of the dataset, i.e., the ideal outputs of the model, are correlated with the unlearned feature, the probe AUC will never reach 0.5 without taking additional measures. For comparison, using the ground-truth labels alone yields a probe AUC of 0.595, providing a reference for the association between the prediction target and the sensitive attribute.

As one can see, the additional metrics do not vary significantly for any of the models. The probe AUC is slightly lower than in the original model, but the unlearning methods do not remove additional information compared to the retrained model. In Fig.~\ref{fig:feature-importance-delta} in the Appendix, one can see that the PI of the proxy-feature "relationship" barely changes when removing the feature "sex", which also suggests that the processing of the proxy feature is not influenced.

The results reveal a distinction between structural feature removal and the elimination of sensitive information from model predictions. Although predictive accuracy remains comparable across all models, removing the sensitive attribute does not consistently improve the investigated fairness metrics. In particular, the demographic parity gap increases from 0.159 for the baseline model to 0.184 after entropy regularization and 0.180 after retraining. Furthermore, the sensitive attribute remains partially recoverable from the model outputs, even when the model is retrained without direct access to it. These observations highlight the limitations of individual feature removal as a strategy for bias mitigation and motivate the development of methods targeting information distributed across multiple features \citep{Datta2017,Kusner2017,Oesterling2024}.

\subsection{Attribute inference relative to retraining\label{sec:data-protection}}
Finally, we investigate if an attacker could infer information about the values of the removed feature in the training data from the reduced models. To test this, we will again use the Adult dataset and assume that the attacker has access to the confidences of the model $\boldsymbol{p}_i$ for the training data and the reduced training set $\mathcal{D}'=\{(\boldsymbol{x}'_i,y_i)\}_{i=1}^N$ that contains the remaining features $\boldsymbol{x}'_i$ and the ground truth labels $y_i$. Ideally, the complete information about the feature that was absorbed during the training of the original model should be removed by the unlearning methods, such that an attacker can infer no additional information from the outputs compared to the outputs of the model that was retrained without the feature in question.

We assume that the attacker knows the removed feature "sex" for a fraction of the training samples, and investigate how much information about the missing values can be inferred from the remaining features $\boldsymbol{x}'_i$ and the ground truth labels $y_i$ in combination with the outputs $\boldsymbol{p}_i$ of the model in question. Note, that this is related to the probe AUC that was computed previously, with the difference that the outputs are now examined in combination with the reduced dataset. This is important, as leaks can be conditional: invisible in the output alone, but clear when the output is compared with what it "should" be for that sample. Again, the amount of recoverable information is quantified as the AUC of a classifier that was trained using the fraction of samples where the attribute is known. In particular, we are interested in the \emph{gain} in AUC when using the outputs of the unlearned model instead of the outputs of the retrained model, which is zero if the attacker could not gain any additional information about the unlearned attribute. To test this, we train a gradient boost classifier for each input combination and a varying fraction of known samples, using the same 10 random splits for each combination, and report the mean AUC gain which is displayed in Table \ref{tab:attack-auc} for different fractions of known samples.

Across all investigated scenarios, the mean increase in attack AUC relative to retraining remains below 0.003. These results suggest that, for the considered attack model and available auxiliary information, the modified classifiers provide little additional predictive information about the removed attribute compared with retraining from scratch. Importantly, this observation does not establish the absence of residual information or statistical indistinguishability from retrained models. Instead, it provides an empirical assessment of attribute inference relative to a retraining baseline and motivates further investigation of formal certification criteria for feature unlearning\citep{Guo2020,koloskova2025}.

\begin{table*}
    \centering
    \caption{Mean AUC gain when using the outputs of the unlearned/ retrained model instead of the outputs of the retrained model in combination with the remaining features and the ground truth labels to predict the removed feature "sex". The values are reported for different fractions of samples for which the attackers now the missing values and which are used to train the gradient boost classifiers.}
    \label{tab:attack-auc}
    \begin{ruledtabular}
    \begin{tabular}{c|c c c c}
          & 50\% known & 10\% known & 5\% known & 1\% known \\
         \hline
        Removal + fine-tuning & $4.7\cdot10^{-5}$ & $5.5\cdot10^{-4}$ & $3.7\cdot10^{-4}$ & $1.9\cdot10^{-3}$\\
        Entropy regularization & $9.3\cdot10^{-5}$ & $5.1\cdot10^{-4}$ & $5.3\cdot10^{-4}$ & $2.8\cdot10^{-3}$ \\
    \end{tabular}
    \end{ruledtabular}
\end{table*}

\section{\label{conclusion}Discussion and outlook}

In this work, we introduced an information-theoretic framework for feature unlearning in tensor networks, exploiting model-intrinsic entanglement entropy to selectively suppress learned feature dependencies. By combining model-agnostic and TN-specific explainability measures, we investigated how learned information can be identified, characterized, and actively modified within a trained model. Our results demonstrate that entropy regularization and Schmidt truncation can approach the predictive performance of models retrained from scratch at substantially reduced computational cost. The effectiveness of these strategies depends on the relevance of the targeted feature and the extent to which the remaining representation can compensate for its removal. Importantly, the entanglement structure of TNs provides a direct mathematical connection between feature relevance, model intervention, and structural feature invariance.

Our fairness analysis reveals a fundamental distinction between removing a feature and removing the information associated with it. While direct dependence on a sensitive attribute can be eliminated, correlated features may retain predictive information about it. Consequently, feature unlearning does not necessarily reduce disparities between demographic groups. Our attribute-inference experiments further indicate that, under the investigated attack scenarios, the outputs of the modified models provide little additional predictive information about the removed attribute compared with models retrained from scratch. These findings motivate extending feature unlearning towards \emph{bias unlearning}. In particular, mutual information between features or groups of features could be incorporated into the optimization objective to suppress undesirable correlations within the learned representation. Extending this approach to higher-order dependencies may enable more selective control of information distributed across multiple features, including proxy relationships that cannot be addressed through individual feature removal alone.

More generally, information-theoretic regularization provides a mechanism for incorporating domain knowledge into the learning process. Constraints on feature entropies and correlations could guide models towards desired representations, with potential applications in robustness, model reduction, fairness, and trustworthy AI.

An important open question concerns the \emph{certifiability} of feature unlearning. While structural feature invariance can be established analytically, it does not imply statistical indistinguishability from a model retrained without the targeted feature \citep{Guo2020,koloskova2025}. Extending existing certification frameworks from the removal of individual training samples to entire input features constitutes a promising direction for future research.

Taken together, our results establish a foundation for extending information-theoretic XAI towards the targeted control of learned representations, with the long-term objective of developing transparent, auditable, and verifiable machine-learning models.


\begin{acknowledgments}
The authors would like to thank Tensor AI Solutions GmbH for supporting this work and providing the code framework that allowed the numerical experiments.
\end{acknowledgments}

\section*{Data availability}
The datasets are openly available at \cite{german_credit} and \cite{adult}. The software used for this research is property of Tensor AI Solutions GmbH and cannot be publicly shared.

\section*{Author contributions}
T.F.\ conceived the study; M.T.\ and M.S.\ developed the methods. M.S. performed the numerical experiments and wrote the manuscript. All authors contributed to the conceptualization and revision of the work.

\section*{Use of AI tools}
The plotting scripts and the simulated attacks in Sec.~\ref{sec:data-protection} were devised with the help of Claude Opus 5.5.
The authors remain fully responsible for the content, analyses, interpretations, and conclusions presented in this work.

\bibliography{refs}


\onecolumngrid
\vspace{1.5\baselineskip}
\twocolumngrid

\setcounter{equation}{0}
\renewcommand{\theequation}{A\arabic{equation}}
\setcounter{figure}{0}
\renewcommand{\thefigure}{A\arabic{figure}}

\section*{End Matter}

\subsection*{Appendix A: How unlearning affects the feature importance metrics}
\begin{figure*}
    \centering
    \includegraphics[width=0.95\linewidth]{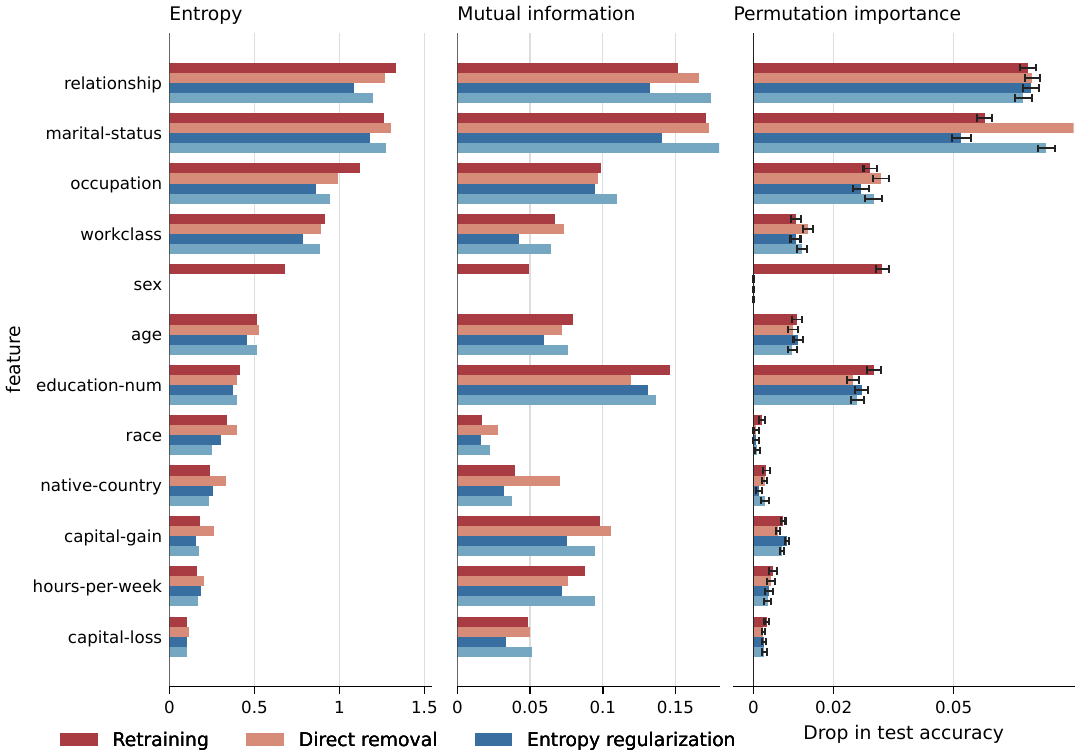}
    \caption{Analysis of how the feature importance metrics are affected by unlearning or removing a feature. The metrics were computed for the four different models of Sec.\ref{sec:bias-analysis} that were trained on the adult dataset and where the feature "sex" was removed. The model were the feature was directly removed was also fine-tuned on the reduced dataset.}
    \label{fig:feature-importance-comparison}
\end{figure*}

\begin{figure*}
    \centering
    \includegraphics[width=0.95\linewidth]{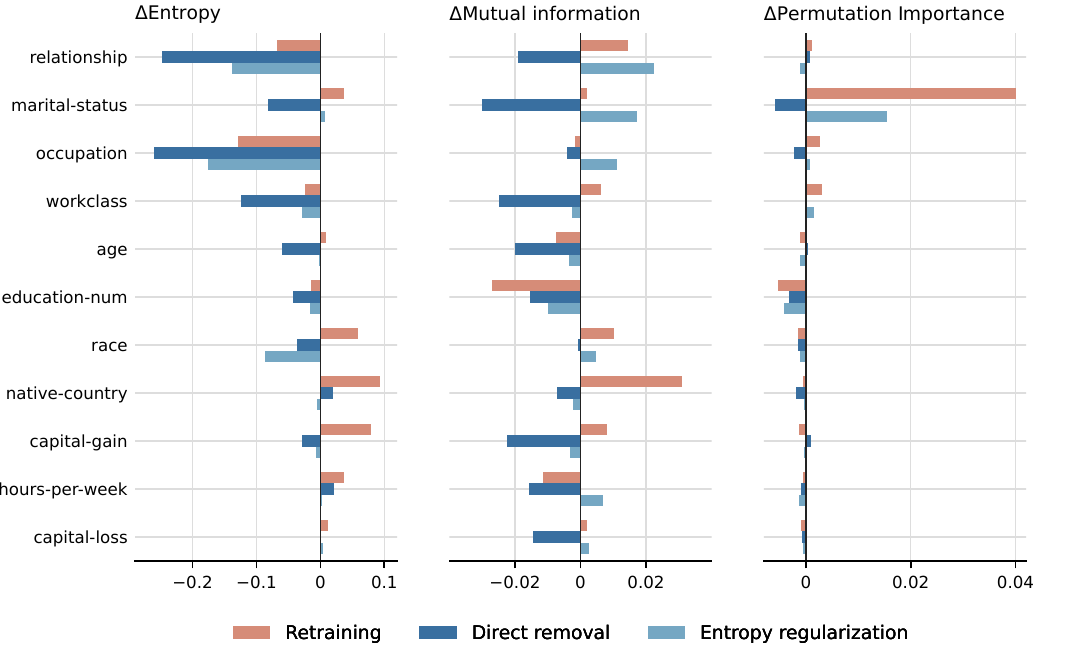}
    \caption{Absolute change in the feature importance metrics w.r.t. to the baseline model triggered by removing/ unlearning the feature "sex" of the adult dataset.}
    \label{fig:feature-importance-delta}
\end{figure*}

Fig.~\ref{fig:feature-importance-comparison} shows a comparison of the three feature importance metrics before and after unlearning/ removing the feature "sex" from the adult dataset. As expected, all values for the feature "sex" drop to zero for the models where it was removed. The absolute changes w.r.t. to the baseline model are displayed in Fig.~\ref{fig:feature-importance-delta}.
One can see a clear correlation in the change of feature entropy for the two information-theoretical unlearning methods (Spearman corr. $r=0.82$), but not for the retrained model. The features where the entropy decreases most are exactly those that are correlated in the baseline model, i.e., the ones with a high feature-feature MI (Compare the uncertainty coefficient of the model of Fig.~\ref{fig:correlations}). For the feature-output MI, there is no clear pattern in the changes. The permutation importance is barely affected, except for the feature "marital-status" which increases substantially for the retrained and unlearned model.

\subsection*{Appendix B: Comparison of the feature importance metrics}
In Table \ref{tab:spearman}, the spearman correlation between the different feature importance metrics is displayed for the baseline model of both the German Credit and the Adult dataset. As mentioned in Sec.~\ref{sec:experiments}, the PIs of the German Credit dataset are unreliable, due to the small sample size. Thus, the low correlation between the feature entropy and the PI, as well as the correlation between the MI and the PI are not meaningful for this dataset. Especially since the same values are much higher for the adult dataset, where the sample size is significantly larger. In fact, the both the entropy and the MI are strongly correlated with the PI for the adult dataset, which can also be observed in Fig.~\ref{fig:baseline-measures-adult}. The strongest correlation is given by the feature entropy and the standard deviation of the PI, which confirms the interpretation of the feature entropy as general feature importance measure.

\begin{table*}[]
    \caption{Spearman correlation between different feature importance metrics for the baseline model of the two datasets.}
    \label{tab:spearman}
    \begin{ruledtabular}
    \begin{tabular}{c c c c}
        First metric & Second metric & German credit & Adult \\
        \hline
        Entropy & MI & 0.576 & 0.559\\
        Entropy & PI & 0.251 & 0.797 \\
        Entropy & PI standard deviation & 0.869 & 0.902\\
        MI & PI & 0.567 & 0.790\\
        MI & PI standard deviation & 0.820 & 0.657\\
    \end{tabular}
    \end{ruledtabular}
\end{table*}

\end{document}